\documentclass[11pt]{article}
\usepackage[preprint]{acl}
\usepackage{times}
\usepackage{latexsym}
\usepackage[T1]{fontenc}
\usepackage[utf8]{inputenc}
\usepackage{microtype}
\usepackage{inconsolata}
\usepackage{graphicx}
\usepackage{tikz}
\usetikzlibrary{arrows.meta}
\usepackage{amsmath,amssymb}
\usepackage{booktabs}
\usepackage{array}
\usepackage{placeins}
\renewcommand{\dbltopfraction}{0.9}

\DeclareRobustCommand{\modelname}[1]{\texttt{#1}}
\hypersetup{
  pdftitle={DxSkill: How Feedback Shapes Clinical Agents' Learning from Experience},
  pdfauthor={Jiawei Xu, Yiming Xiong, Yining Wu, Jinrui Fang, Eunseo Kang, Yan Han, Peihao Wang, Pan Li, Ying Ding},
  pdfkeywords={large language models, clinical diagnosis, LLM agents, learning from experience, agent skills}
}

\title{DxSkill: How Feedback Shapes\\Clinical Agents' Learning from Experience}
\author{%
  Jiawei Xu\textsuperscript{1,*}\quad Yiming Xiong\textsuperscript{1,*}\quad Yining Wu\textsuperscript{1}\quad Jinrui Fang\textsuperscript{1}\quad Eunseo Kang\textsuperscript{1}\\
  \textbf{Yan Han\textsuperscript{2}\quad Peihao Wang\textsuperscript{1}\quad Pan Li\textsuperscript{3}\quad Ying Ding\textsuperscript{1}}\\[4pt]
  {\normalsize \textsuperscript{1}The University of Texas at Austin \quad
  \textsuperscript{2}Microsoft \quad \textsuperscript{3}Georgia Institute of Technology}\\[1pt]
  {\small\ttfamily \href{mailto:jiaweixu@utexas.edu}{jiaweixu@utexas.edu}}\\
  {\small \textsuperscript{*}\,Jiawei Xu and Yiming Xiong share first authorship.}}

\begin{document}
\maketitle
\raggedbottom

\begin{abstract}
Physicians continually refine their diagnostic reasoning by learning from patient encounters and feedback. Can language-model-based clinical agents similarly turn experience into reusable skills that improve future diagnoses?
We introduce DxSkill, a framework in which agents diagnose patients, reflect on each encounter, and revise skills without changing model weights.
On the MIMIC Clinical Decision Making (MIMIC-CDM) benchmark, we compare five feedback conditions, ranging from reflection on the encounter alone to clinical guidelines and personalized advice from a stronger model.
For the Qwen student, reflection without correctness feedback reduces accuracy from 77.5\% to 28.2\%, whereas providing the correct diagnosis yields 86.9\%.
Personalized teacher advice reaches 89.1\% while lowering simulated clinical costs relative to no skill learning.
Further experiments show that skill organization and patient order affect learning, while the advantage of a stronger skill reviser narrows when the correct diagnosis is provided.
Tracing skill revisions reveals how agents discard useful instructions or retain harmful rules. Targeted edits to these skills improve diagnosis or restore laboratory access in the skill libraries examined.
These findings suggest that reusable agent skills can support learning across clinical encounters, but their value depends on the feedback received and how experience is translated into guidance for future patients.

\unskip Our code is hosted at \href{https://github.com/jiaweixu98/DxSkill-Feedback}{{\small\texttt{github.com/jiaweixu98/DxSkill-Feedback}}}.
\end{abstract}

\section{Introduction}
\label{sec:introduction}
\begin{figure}[!t]
\centering
\includegraphics[width=0.90\columnwidth]{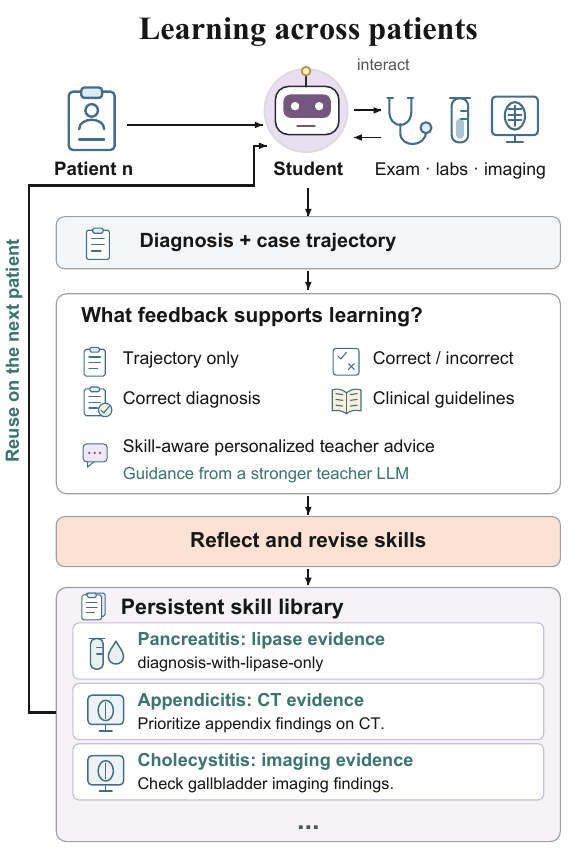}
\caption{\textbf{Learning across clinical encounters.} A student diagnoses patients and revises reusable skills from five forms of feedback. The skill library carries experience to subsequent patients without changing model weights. Disease-related entries are illustrative; the lipase skill is expanded in Figure~\ref{fig:architecture}.}
\label{fig:framework}
\end{figure}

Physicians refine diagnostic reasoning through patient encounters, clinical knowledge, and feedback \citep{nationalacademies2015diagnosis}. Can LLM-based clinical agents similarly learn from successive encounters? They select examinations, laboratory tests, and imaging, interpret findings, and diagnose \citep{hager2024clinical,almansoori2025medagentsim}. Retaining lessons from these decisions could improve future diagnoses \citep{ren2026dxevolve}.

Learning across patients requires more than remembering encounters. Episodic experience can inform semantic knowledge and procedural guidance, a distinction also useful for language agents \citep{sumers2024coala}. Reusable skills make this guidance explicit as instructions for future tasks. Curated skills improve performance across tasks, and clinical guidelines can be converted into diagnostic skills refined with case--diagnosis pairs \citep{li2026skillsbench,cao2026guideskill}. The question is what agents should retain from their own encounters and what information helps them decide.

Feedback can guide these decisions \citep{shinn2023reflexion,zhao2024expel}. An agent reviewing only its actions and diagnosis must judge for itself what to reinforce or revise. Outcome feedback anchors reflection in diagnostic correctness \citep{ren2026dxevolve,cao2026guideskill}; guidelines and model-generated critiques offer principles and advice \citep{cao2026guideskill,he2026evoclinician}. We also consider a stronger teacher that reviews both the encounter and the student's existing skills. We ask: \emph{how do these forms of feedback shape learned skills and diagnostic performance on subsequent patients?}

We introduce \textbf{DxSkill} to study this question on MIMIC-CDM \citep{hager2024clinical}. After each training encounter, the student reflects using assigned feedback and revises written skills for later patients. We compare five feedback conditions and examine the roles of the reviser, skill organization, and patient order. Explicit skills let us trace revisions and test whether editing particular instructions changes diagnostic behavior.

Our contributions are threefold:
\begin{itemize}
    \item \textbf{A systematic study of feedback for clinical skill learning.} DxSkill compares five forms of feedback, from diagnostic outcomes to clinical guidelines and personalized teacher advice, examining how they shape learning from patient encounters.
    \item \textbf{Experiments on how agents learn from feedback.} Teacher editing, fixed disease skills, and mixed versus disease-blocked practice test how the reviser, skill organization, and patient order affect diagnostic performance.
    \item \textbf{Tracing and intervening in learned skills.} We trace skill revisions and test targeted edits, showing how restoring a discarded skill and removing a harmful instruction within a skill affect diagnosis and laboratory-test use.
\end{itemize}

\section{Related Work}
\label{sec:related_work}
\begin{figure*}[t]
\centering
\includegraphics[width=0.88\textwidth]{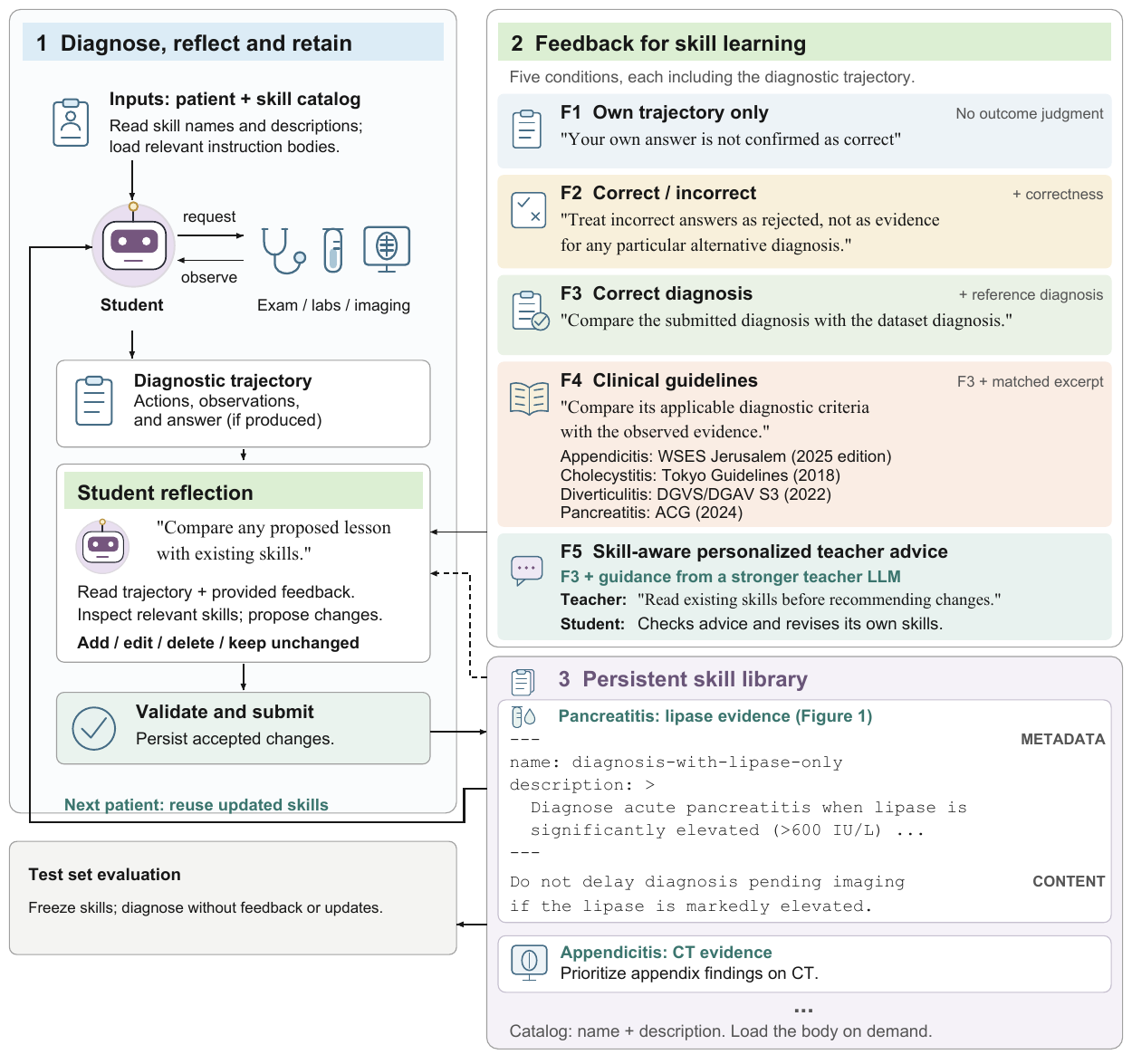}
\caption{\textbf{DxSkill's learning pipeline and feedback interfaces.} Left: diagnosis, reflection, validated revision, and reuse. Right: prompt excerpts, guideline sources, and a library with the lipase skill from Figure~\ref{fig:framework} expanded as an abbreviated \texttt{SKILL.md}. Names and descriptions support skill discovery; full instructions are loaded on demand. Dashed arrows show inspection during reflection; solid arrows show diagnosis and updates. On the test set, the library is frozen and the agent receives no feedback.}
\label{fig:architecture}
\end{figure*}

\paragraph{Clinical interaction and learning across patients.}
Agents interleave reasoning and actions to obtain evidence \citep{yao2023react}, including recorded clinical observations or simulated patient responses \citep{hager2024clinical,almansoori2025medagentsim}. Test selection affects diagnostic accuracy and cost \citep{nori2025sequential}. Across encounters, DxEvolve distills trajectories into retrievable guidance \citep{ren2026dxevolve}, while EvoClinician uses action-level feedback to revise prompts and memory \citep{he2026evoclinician}. Other approaches retain episodes, procedural rules, and tool-reliability records using estimates of skill utility \citep{shen2026evomedagent,sun2026skemex}. DxSkill studies how feedback shapes reusable skills and their effects on diagnosis and test requests.

\paragraph{Reusable LLM agent skills and instruction optimization.}
Agents retain experience as reflections, executable skills, or textual insights \citep{shinn2023reflexion,wang2024voyager,zhao2024expel}. ACE preserves useful detail through incremental context curation \citep{zhang2026ace}. GEPA proposes reflective prompt updates and selects candidates through Pareto-based search \citep{agrawal2026gepa}; SkillOpt applies bounded edits to skills and accepts them when performance on a separate validation set improves \citep{yang2026skillopt}. Yet unsupported self-correction can degrade reasoning, and plausible medical errors are difficult to recognize \citep{huang2024selfcorrect,pandit2025medhallu}. DxSkill compares outcome feedback, guidelines, and personalized advice for revising textual clinical skills, then traces and intervenes in those skills to assess their effects on later patients.

\section{Methodology}
\label{sec:methodology}
DxSkill learns across encounters by revising reusable textual agent skills, with all model weights fixed (Figure~\ref{fig:architecture}).
Let $L_t$ denote the agent skill library after training case $t$. Unless specified otherwise, learning starts with an empty library, $L_0=\varnothing$.

\subsection{The Clinical Learning Loop}
\label{sec:skills}
\paragraph{1. Diagnose.}
For patient $t$, the agent starts a fresh conversation with the patient's history and the names and short descriptions of skills in $L_{t-1}$, which may be empty.
It can load relevant skills and request recorded clinical observations \citep{hager2024clinical}: physical examination findings, including blood pressure, temperature, heart rate, and abdominal signs when available; laboratory tests, such as white blood cell count and serum lipase; and imaging reports, such as CT or ultrasound.
The library stays fixed during diagnosis. The encounter ends with a diagnosis and proposed treatment or at the interaction limit. We denote the resulting record of actions, observations, and answer by $\tau_t$.

\paragraph{2. Reflect.}
A separate reflection session reviews $\tau_t$, the current library $L_{t-1}$, and the assigned feedback $f_t$, following experience-based reflection \citep{shinn2023reflexion,zhao2024expel}.
The revising agent proposes a library $\widetilde L_t$ by adding, editing, or deleting skills, or keeping them unchanged:
\begin{equation}
\widetilde L_t = \operatorname{Reflect}(\tau_t,L_{t-1},f_t).
\end{equation}
It may review earlier training cases with the same type of feedback, but cannot access future cases or evaluation outcomes.

\paragraph{3. Validate and retain.}
Validation checks that each skill has a valid name, a nonempty short description, and an instruction body, that library capacity is respected, and that the resulting skills can be loaded.
An accepted submission sets $L_t=\widetilde L_t$. Otherwise, $L_t=L_{t-1}$.
The next patient starts a fresh conversation with $L_t$.
Appendix~\ref{sec:prompts_tools} gives the core prompts and tool interfaces.

\begin{table}[!b]
\centering\small
\setlength{\tabcolsep}{4pt}
\begin{tabular}{@{}llr@{}}
\toprule
Model & Thinking & Acc. (\%) \\
\midrule
\modelname{Qwen3-30B-A3B FP8} & Off & 77.5 \\
\modelname{Gemma 4 12B-it BF16} & Off & 79.4 \\
\addlinespace[2pt]
\modelname{Qwen3.8-27B FP8} & Off & 78.5 \\
\modelname{Qwen3.8-27B FP8} & On & \textbf{85.1} \\
\bottomrule
\end{tabular}
\caption{\textbf{Diagnostic baselines for the student and teacher models.} Accuracy without learned skills. \modelname{Qwen3-30B-A3B} and \modelname{Gemma} serve as students, while \modelname{Qwen3.8-27B} supplies teacher advice or edits. Additional models appear in Appendix Table~\ref{tab:model_screening}.}
\label{tab:model_selection}
\end{table}

\subsection{Five Feedback Conditions}
\label{sec:feedback}
The five conditions vary $f_t$, the information supplied during reflection. All provide the encounter record and whether the session finished normally.
\begin{itemize}
\item \textbf{Feedback 1 (F1): own trajectory only.} No judgment of diagnostic correctness is supplied.
\item \textbf{Feedback 2 (F2): correct/incorrect.} In addition to F1, the agent receives a binary judgment of diagnostic correctness.
\item \textbf{Feedback 3 (F3): correct diagnosis.} In addition to F2, the agent receives the reference diagnosis.
\item \textbf{Feedback 4 (F4): clinical guidelines.} In addition to F3, the agent receives a relevant excerpt from published disease-specific guidelines. Sources include WSES Jerusalem, Tokyo, DGVS/DGAV, and ACG guidelines, detailed with citations in Appendix~\ref{sec:guideline_sources}.
\item \textbf{Feedback 5 (F5): skill-aware personalized teacher advice.} A stronger teacher, \modelname{Qwen3.8-27B-FP8}, reviews the patient history, trajectory, outcome record, current skill catalog, and names of skills loaded during diagnosis. It recommends which lessons and skills to retain or revise. The student receives this advice alongside the outcome record and makes the skill updates itself. Table~\ref{tab:model_selection} reports the diagnostic baselines motivating the student and teacher choices.
\end{itemize}

\subsection{Skill Revision, Library Structure, and Patient Order}
\label{sec:organization_order}
\paragraph{1. Skill reviser: student or teacher.}
In the main experiments, the student both diagnoses patients and revises its own skills, including under F5.
To isolate the effect of the reviser, we instead let \modelname{Qwen3.8-27B-FP8} edit $L_{t-1}$ directly under F1, F2, and F3, keeping \modelname{Qwen3-30B-A3B} \citep{qwen3technicalreport} as the diagnosing agent.
The no-learning control keeps $L_t=\varnothing$ throughout and skips reflection.

\paragraph{2. Skill library: free or fixed.}
The free condition starts from $L_0=\varnothing$ and allows skills to be added, edited, or deleted within the library capacity.
The fixed condition maintains $|L_t|=4$, with one named skill for each disease: appendicitis, cholecystitis, diverticulitis, and pancreatitis.
Each body initially states ``No learned instructions yet.'' Names and count are fixed, while descriptions and bodies remain editable after any case. In both conditions, the agent chooses which skills to load during diagnosis.

\paragraph{3. Patient order: mixed or disease-blocked.}
The mixed condition uses the original interleaved patient sequence. The blocked condition groups the same patients by disease, in the order appendicitis, cholecystitis, diverticulitis, then pancreatitis, preserving their relative order within each group.
The library carries over between groups.
We cross the two library structures with the two patient orders in a $2\times2$ design. All four conditions use student revision, F3 feedback, and the same 250 training patients.

\subsection{Frozen Evaluation and Skill Interventions}
\label{sec:frozen}
At checkpoint $k$, we freeze $L_k$ and evaluate it on patients in the test set. Each patient starts a fresh conversation with the same $L_k$, without feedback or skill updates. We evaluate both intermediate checkpoints and the final library $L_{250}$.
For an intervention, we edit a specific skill or instruction to obtain $L_k^{\mathrm{edit}}$, keeping the rest of $L_k$ unchanged. We then compare $L_k^{\mathrm{edit}}$ with $L_k$ on the same patients in the test set to assess how the edit affects diagnostic behavior.

\section{Experimental Setup}
\label{sec:experimental_setup}
\begin{table*}[!t]
\centering\small
\setlength{\tabcolsep}{5pt}
\renewcommand{\arraystretch}{1.12}
\begin{tabular*}{\textwidth}{@{\extracolsep{\fill}}lcc@{}}
\toprule
 & \multicolumn{2}{c}{Student clinical agent diagnoses and revises its own skills} \\
\cmidrule(l){2-3}
Feedback & Qwen3-30B-A3B & Gemma 4 12B-it \\

\midrule
F1: Own trajectory only & 28.2 & 82.2 \\
F2: Correct/incorrect & 81.4 & 83.1 \\
F3: Correct diagnosis & \underline{86.9} & 82.0 \\
F4: Clinical guidelines & 83.4 & \underline{84.4} \\
F5: Skill-aware personalized teacher advice & \textbf{89.1} & \textbf{87.3} \\
\midrule
No skill learning \citep{shi2026programmingparadigmspatiotemporalcomposability} & 77.5 & 79.4 \\
MIMIC-CDM ReAct agent \citep{hager2024clinical} & 66.0 & 65.0 \\
DxEvolve \citep{ren2026dxevolve} & 80.2 & 81.9 \\
\bottomrule
\end{tabular*}
\caption{\textbf{Effect of feedback on student clinical agent skill learning.} Diagnostic accuracy (\%) on the test set across different feedback conditions. Bold marks the highest accuracy in each model column, and underlining marks the second highest.}
\label{tab:main}
\end{table*}

\paragraph{Patients and evaluation protocol.}
We use MIMIC-CDM 1.1 \citep{hager2024clinical}, curated from MIMIC-IV \citep{johnson2023mimiciv}, covering appendicitis, cholecystitis, diverticulitis, and pancreatitis.
The agent learns from 250 patient encounters and is evaluated on a test set of 400 patients, with no patient overlap between training and evaluation.
We evaluate the final library after all 250 cases and intermediate libraries during learning. For disease-blocked learning, intermediate evaluations follow each disease block.

\paragraph{Models and baselines.}
\modelname{Qwen3-30B-A3B-\allowbreak Instruct-2507-FP8} \citep{qwen3technicalreport} performs diagnosis and student reflection. \modelname{Qwen3.8-27B-FP8} provides stronger-model feedback and serves as the reviser in the teacher-editing ablation.
We also evaluate \modelname{Gemma 4 12B-it} as a student to examine learning across model families.
Table~\ref{tab:model_selection} places these choices in context: without learned skills, the two students have similar diagnostic accuracy, while \modelname{Qwen3.8-27B} with thinking performs better. These diagnostic baselines motivate the teacher choice, whose value for skill revision is tested separately. Additional no-skill model results appear in Appendix Table~\ref{tab:model_screening}.
The no-skill baseline uses the same diagnosis agent, implemented with DeepSeek Harness \citep{shi2026programmingparadigmspatiotemporalcomposability}, with an empty skill library and no reflection.
We include the ReAct clinical decision-making agent provided with MIMIC-CDM \citep{hager2024clinical} as a separate baseline.
We also compare with DxEvolve \citep{ren2026dxevolve}, using the same diagnosis model and training patients while retaining its native prompts, executor, and experience retrieval.

\paragraph{Diagnostic performance.}
\label{sec:metric}
Accuracy is the proportion of test patients for whom the agent returns a valid answer identifying the correct disease.
Ambiguous diagnoses, invalid outputs, and unfinished sessions count as incorrect. Treatment quality is not evaluated.
DxEvolve is scored on the diagnosis extracted by its native parser.
We report accuracy differences in percentage points. For skill interventions, we compute paired 95\% patient-bootstrap intervals, stratified by disease. Scoring details appear in Appendix~\ref{sec:evaluation_statistics}.

\section{Results}
\label{sec:results}

\subsection{Feedback for Student Skill Learning}
\paragraph{Outcome feedback changes whether learning helps or harms diagnosis.}
With \modelname{Qwen3-30B-A3B} revising its own skills, final accuracy rises from 28.2\% with trajectories alone (F1) to 81.4\% with correctness (F2) and 86.9\% with the correct diagnosis (F3), compared with 77.5\% without skill learning (Table~\ref{tab:main}).
Under F1, the student clinical agent does not know whether its final diagnosis for the just-completed encounter was correct, leaving it uncertain which decisions to reinforce or revise. These comparisons show the value of an external check on the encounter: the same student clinical agent learns more useful skills when reflection can draw on the diagnostic outcome.

\paragraph{Feedback benefits depend on the student clinical agent.}
For \modelname{Qwen3-30B-A3B}, clinical guidelines yield 83.4\%, while skill-aware personalized teacher advice reaches 89.1\%, exceeding both reference-diagnosis feedback (86.9\%) and no skill learning (77.5\%). The contrast with trajectory-only learning shows how strongly this student's learning depends on the feedback it receives.
\modelname{Gemma 4 12B-it} shows a different pattern: F1--F3 yield similar, modest gains, reaching 82.0--83.1\% from a 79.4\% baseline. Providing diagnostic correctness or the reference diagnosis therefore has less influence on its final performance. Clinical guidelines raise accuracy to 84.4\%, and personalized teacher advice yields its highest score, 87.3\%.
Thus, although the value of outcome feedback differs between students, advice tailored to the encounter and existing skills achieves the highest accuracy for both (Table~\ref{tab:main}). In all five conditions, the student clinical agent makes its own skill updates.

\begin{figure}[tb]
\centering
\includegraphics[width=\columnwidth]{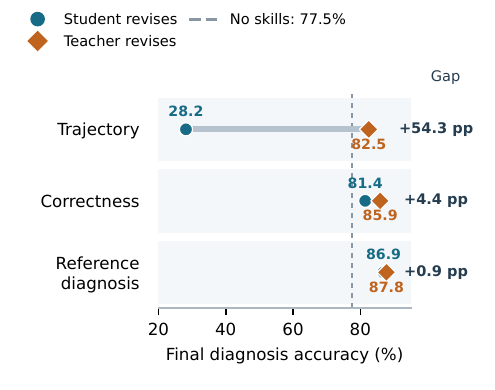}
\caption{\textbf{Outcome feedback reduces the advantage of teacher skill revision.} The diagnosing clinical agent is always \modelname{Qwen3-30B-A3B}. Each row fixes the feedback and compares student skill updates with direct updates by \modelname{Qwen3.8-27B-FP8}. Points show diagnostic accuracy on the test set. Gap labels give teacher minus student accuracy in percentage points.}
\label{fig:teacher_editing}
\end{figure}

\subsection{Who Revises the Skills?}
\paragraph{Providing the correct diagnosis narrows the teacher-editing advantage.}
In this comparison, \modelname{Qwen3-30B-A3B} diagnoses every patient during both learning and evaluation. Within each feedback condition, only the skill reviser changes: either the student updates its own library or \modelname{Qwen3.8-27B-FP8} edits it directly (Figure~\ref{fig:teacher_editing}).
With trajectories alone, teacher editing raises accuracy from 28.2\% to 82.5\%, a 54.3-point gain. This gap suggests that extracting useful skills without an explicit diagnostic judgment depends strongly on the reviser's capabilities. The teacher advantage falls to 4.4 points with correctness feedback and 0.9 points with the reference diagnosis. Explicit outcome feedback therefore reduces the performance gap between student and teacher revision, allowing the student to learn skills that support nearly the same diagnostic accuracy under F3.

\subsection{Simulated Clinical Cost in US Dollars}
\begin{figure}[!htbp]
\centering
\includegraphics[width=\columnwidth]{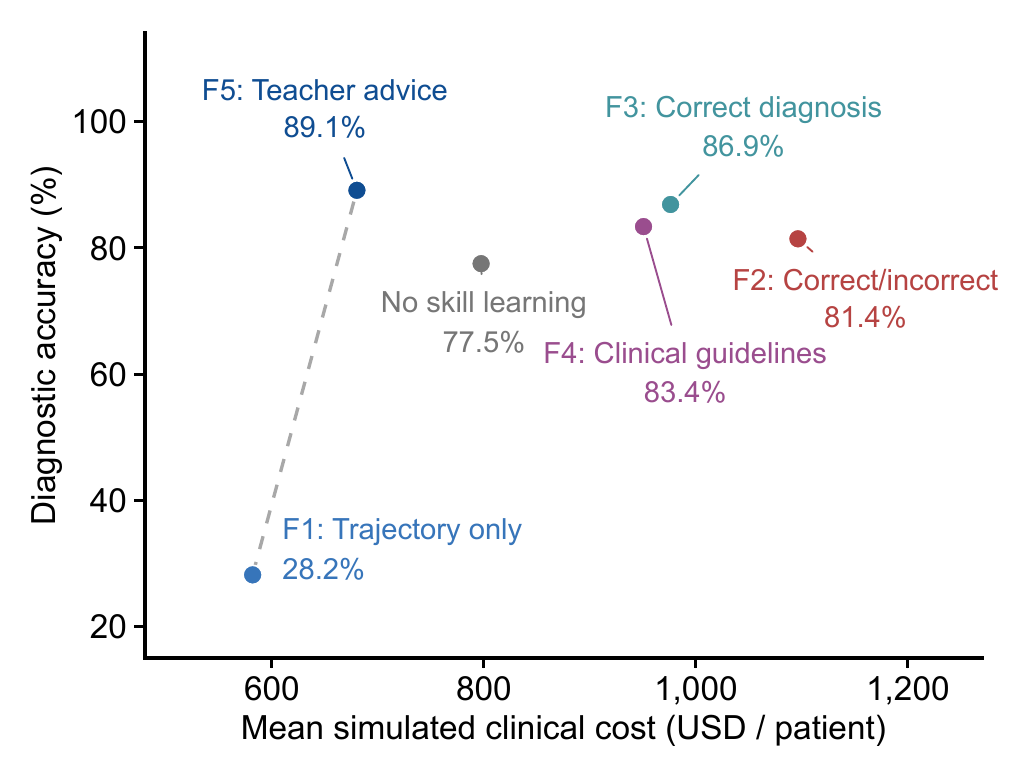}
\caption{\textbf{Accuracy and simulated clinical cost.} Each point represents a feedback condition or the no-learning baseline from Table~\ref{tab:main}. Costs combine physician visits and requested investigations, averaged over all evaluation attempts. The dashed line marks the best observed trade-offs between accuracy and cost.}
\label{fig:clinical_cost}
\end{figure}

Following the approach of \citet{nori2025sequential}, we estimate diagnostic costs in US dollars by assigning the same prices to physician visits and requested tests across feedback conditions (Figure~\ref{fig:clinical_cost}). The agents were not instructed to reduce costs during learning or evaluation. Personalized teacher advice achieves 89.1\% accuracy at an estimated \$680 per patient, compared with 77.5\% at \$797 without skill learning; clinical guidelines yield 83.4\% at \$951. Trajectory-only reflection costs less (\$582) but performs poorly, showing why lower expenditure alone is not an improvement. Unit prices, sources, and calculation details appear in Appendix~\ref{sec:clinical_cost_details}.

\begin{figure}[!htbp]
\centering
\includegraphics[width=\columnwidth]{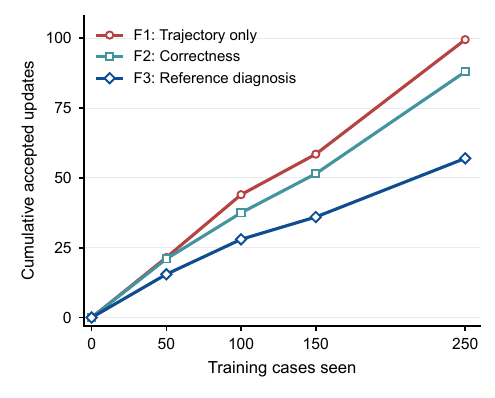}
\caption{\textbf{Skill revision activity across feedback conditions.} Cumulative accepted library updates by the Qwen student clinical agent under F1--F3, averaged over two learning runs. Markers indicate saved checkpoints. Rejected proposals are excluded.}
\label{fig:main_skill_dynamics}
\end{figure}

\begin{figure*}[!t]
\centering
\includegraphics[width=0.82\textwidth]{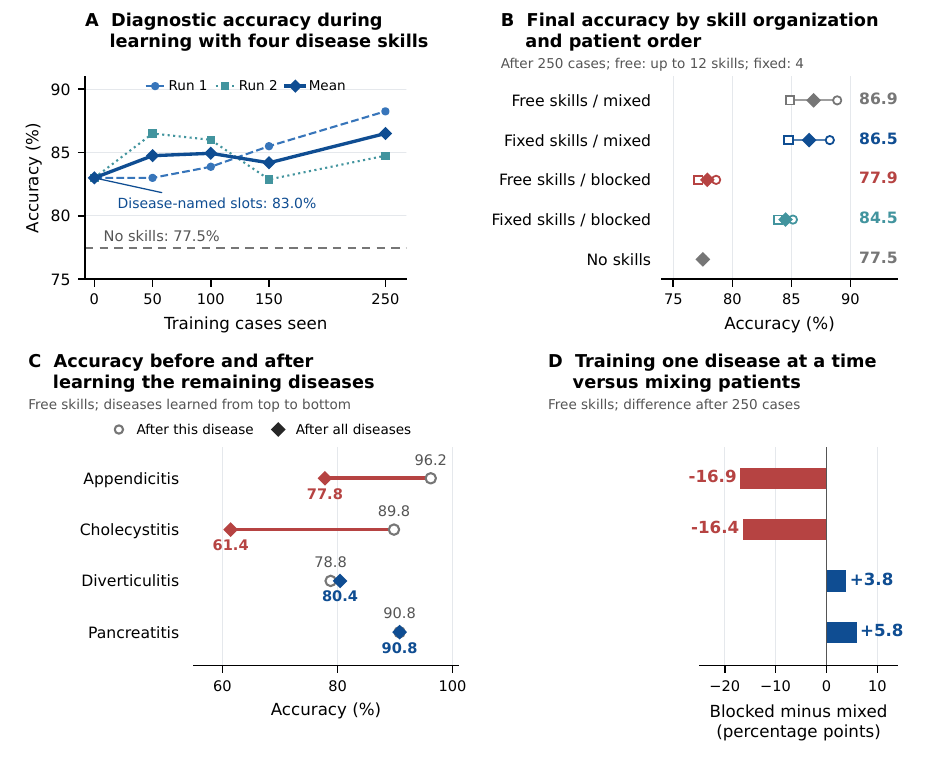}
\caption{\textbf{Skill organization and patient order affect learning.} Qwen diagnoses and revises skills with reference-diagnosis feedback (F3). \textbf{A:} Mixed-order learning with four disease-named skills, initially without learned instructions; the dashed line is the no-skill baseline. \textbf{B:} Final accuracy after 250 patients, with free organization (up to 12 skills) or four fixed skills and mixed or blocked order. Diamonds mark means; circles/squares mark runs. \textbf{C:} Free-library accuracy after each disease's block versus after all four blocks, listed in training order. \textbf{D:} Final blocked-minus-mixed accuracy by disease; negative values favor mixed order.}
\label{fig:organization_dynamics}
\end{figure*}

\subsection{How Experience Is Organized and Retained}
\label{sec:organization_results}
The preceding comparisons assess learning through diagnostic accuracy and clinical expenditure. We now examine how continued learning changes the skill library and how these changes affect diagnosis on later patients.

\paragraph{More skill updates do not necessarily mean better diagnosis.}
Trajectory-only learning (F1) produces more accepted library updates than reference-diagnosis feedback (F3), despite much lower final diagnostic accuracy (Figure~\ref{fig:main_skill_dynamics} and Table~\ref{tab:main}). Revision activity alone therefore does not indicate useful learning. The following comparisons hold reference-diagnosis feedback fixed to examine how skill organization and patient order affect learning.

\paragraph{Skill organization and patient order.}
With mixed patient order, four fixed disease skills achieve 86.5\% final accuracy, close to 86.9\% with a freely organized library (Figure~\ref{fig:organization_dynamics}B). Panel A separates the benefit of initialization from subsequent learning: the disease-named skills begin without learned instructions at 83.0\% accuracy, and learning adds 3.5 percentage points. A separate matched control confirms that disease names provide a useful cue before learning, whereas generic skill names provide little benefit (Appendix~\ref{sec:organization_details}).

Reordering the same 250 patients into successive disease blocks reduces final accuracy by 2.0 points with fixed disease skills and 9.0 points with free organization (panel B). Panel C traces what happens within the freely organized library: appendicitis and cholecystitis accuracy decline as later disease blocks are learned, whereas diverticulitis accuracy improves. Pancreatitis is the last block, so there is no subsequent learning against which to assess its retention. Panel D compares the final blocked and mixed-order libraries disease by disease. These results suggest that fixed disease skills can reduce the performance loss from blocked practice, although only one disease order was tested.

\begin{figure*}[!t]
\centering
\includegraphics[width=0.94\textwidth]{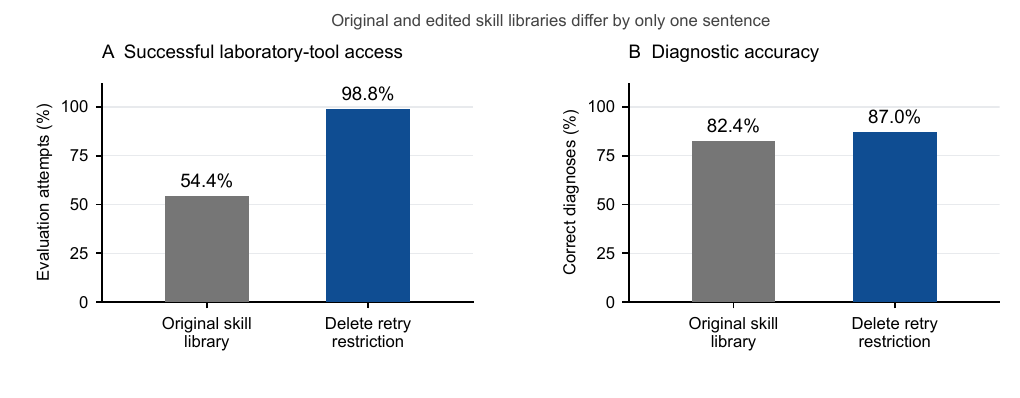}
\caption{\textbf{Removing a retry restriction from a skill improves tool access and diagnosis.} The two skill library versions differ only by deletion of the sentence prohibiting retries after a tool-availability error. \textbf{A:} Percentage of evaluation attempts with a successful laboratory-tool call. \textbf{B:} Diagnostic accuracy on the test set. No corrected tool name or new clinical information is added.}
\label{fig:tool_recovery}
\end{figure*}

\subsection{How Skill Content Affects Later Diagnoses}
\label{sec:skill_effects}
We examine two cases in which skill revision changes later diagnostic behavior. The first restores a deleted skill. The second removes one instruction from an existing skill. In each case, we compare the original and edited libraries on the test set.

\paragraph{A useful skill can be deleted.}
In one student-revision run, the agent deletes a skill for interpreting appendicitis imaging after judging it redundant. We test two interventions on the final skill library (Table~\ref{tab:retained_guidance}). Intervention~1 adds the deleted skill back, increasing accuracy from 75.4\% to 79.9\%. Intervention~2 replaces a later skill with the deleted skill, reaching 80.4\% while keeping the library at 12 skills. The improvement therefore does not require more skills. Both interventions show that the deleted skill remains useful for later diagnoses.
\begin{table}[t]
\centering\small
\setlength{\tabcolsep}{4pt}
\renewcommand{\arraystretch}{1.12}
\begin{tabular}{@{}p{0.52\columnwidth}rr@{}}
\toprule
Skill library & Skills & Accuracy (\%) \\
\midrule
Original skill library version & 12 & 75.4 \\
\addlinespace[2pt]
Intervention 1: Add back the deleted skill & 13 & 79.9 \\
\addlinespace[2pt]
Intervention 2: Replace a later skill with the deleted skill & 12 & 80.4 \\
\bottomrule
\end{tabular}
\caption{\textbf{Restoring a deleted skill improves diagnosis.} Both interventions restore the same appendicitis-imaging skill to the original final skill library. Intervention~2 preserves the number of skills.}
\label{tab:retained_guidance}
\end{table}

\paragraph{A transient tool error becomes a persistent restriction.}
The stronger reviser mistakes an abbreviated laboratory-tool name for an unavailable tool and writes an instruction into a skill prohibiting retries. The retained sentence tells the agent that an unknown-tool error, or a similar availability error, means the tool does not exist and must not be retried. A recoverable naming error thus becomes a restriction on future encounters.

\paragraph{Removing the instruction restores evidence gathering.}
We compare the original skill library with a copy that differs only by deletion of this sentence, evaluating both on the same patients. The edit supplies neither a corrected tool name nor new clinical information. Successful laboratory-tool access rises from 54.4\% to 98.8\%, and diagnostic accuracy rises from 82.4\% to 87.0\% (Figure~\ref{fig:tool_recovery}). This comparison links an instruction retained in a skill to impaired evidence gathering and diagnosis on later patients.

The intervention protocols and results appear in Appendix~\ref{sec:historical_analyses}.

\FloatBarrier
\section{Conclusion}
\label{sec:conclusion}
Learning from patient encounters requires decisions about which skills to add, revise, and preserve. DxSkill shows why these decisions deserve evaluation in their own right: a revision can remove a useful skill or introduce an instruction that impairs later diagnosis, even when outcome feedback is available. A next step is to test proposed skill updates on separate validation patients before retaining them, including checks that gains on newly encountered diseases do not come at the expense of earlier ones. Recording the encounters behind each update and retaining earlier skill versions could make harmful changes easier to trace and reverse. Longer learning sequences across a broader range of diseases and clinical settings would help establish whether these approaches support sustained improvement. The goal is a clinical agent whose skill library becomes more useful as experience accumulates, with improvements that remain measurable on future patients.

\section*{Limitations}
Our experiments primarily study relatively small, open-weight models, with limited coverage of the most capable models. The findings are therefore most relevant to smaller clinical agents intended for edge deployment. Whether the same feedback and skill-learning patterns hold for frontier models remains to be established. The clinical evaluation covers four diseases in a retrospective dataset. Scoring covers diagnostic correctness and completion, not treatment quality or external clinical validity. Broader evaluation across patients, diseases, and clinical settings would help establish how well the observed effects generalize. Another direction is to evaluate each proposed skill library against the current one on a small, independent development set, accepting the update only when it passes a prespecified regression tolerance. This should account for disease-specific losses, evaluation cost, and overfitting through repeated development-set use.

\section*{Ethical considerations}
\label{sec:ethics}
This study uses MIMIC-CDM, a retrospective benchmark derived from de-identified MIMIC-IV records of real patient encounters \citep{hager2024clinical,johnson2023mimiciv}. The authors have completed the training required for MIMIC data use. De-identification protects patient privacy but does not remove the need for responsible handling; access to and use of these records remain subject to the applicable data-use terms.

The agents may produce inaccurate or unsupported clinical statements, inherit biases from the data or models, and recommend inappropriate investigations or diagnoses. Benchmark accuracy does not establish clinical safety or effectiveness. This work is intended solely for retrospective research and methodological evaluation. Agent outputs and learned skills are not medical advice, should not guide patient care, and must not substitute for qualified clinical judgment. Any future clinical application would require independent validation, appropriate oversight, and assessment of safety and bias.

\bibliography{custom}

\clearpage
\appendix
\makeatletter
\setlength{\@fptop}{0pt}
\makeatother
\setcounter{dbltopnumber}{2}
\renewcommand{\dbltopfraction}{0.55}
\section{Experimental Protocol}
\label{sec:implementation_details}
\subsection{Patients and Evaluation}
\label{sec:evaluation_cohorts}
The main test set contains 400 patients: 178 with appendicitis, 81 with cholecystitis, 46 with diverticulitis, and 95 with pancreatitis, with one admission per patient. Training uses 250 separate patients. Evaluation freezes the skills and provides no outcome feedback.
For each skill-learning condition in Table~\ref{tab:main}, we use two independent training seeds and evaluate each final library with two inference seeds; reported accuracy averages the two evaluations within each training seed and then averages across training seeds.

\subsection{Diagnostic Scoring}
\label{sec:evaluation_statistics}
Accuracy includes every attempt; invalid answers and unfinished sessions count as incorrect. Treatment quality is not evaluated. DxEvolve uses the diagnosis extracted by its native parser.

\subsection{Learning Procedure and Settings}
The student clinical agents use \modelname{Qwen3-30B-A3B-\allowbreak Instruct-2507-FP8} and \modelname{Gemma 4 12B-it} for diagnosis and skill revision, with thinking disabled. \modelname{Qwen3.8-27B-FP8} supplies teacher advice or directly revises skills in the teacher-editing comparison, using a low reasoning setting.
The context window is 64K tokens, with a default maximum output length of 4K tokens per model call.
Trajectory-only reflection withholds evaluator outcomes; correctness adds the binary judgment; reference-diagnosis feedback supplies the evaluation record, including the reference diagnosis, correctness and output-format judgments, execution status, and token usage.
DxEvolve retains its native prompts, ReAct parser, and BGE/FAISS experience retrieval. PubMed and guideline retrieval are disabled; experience retrieval remains enabled. Diagnosis and experience learning use the same \modelname{Qwen3-30B-A3B} student clinical agent, with temperature 0.1, top-$p$ 0.7, and top-$k$ 50.

\subsection{Additional Diagnostic Baselines}
Table~\ref{tab:model_screening} reports the broader model screening without skill learning, including the evaluated thinking modes.
\begin{table}[!htbp]
\centering\small
\setlength{\tabcolsep}{3pt}
\begin{tabular}{@{}llr@{}}
\toprule
Model & Thinking & Acc. (\%) \\
\midrule
Qwen3-30B-A3B FP8 & Off & 77.50 \\
Qwen3.8-27B-FP8 & On & \textbf{85.13} \\
Qwen3.8-27B-FP8 & Off & 78.50 \\
Gemma 4 E4B & Off & 59.40 \\
Gemma 4 E4B & On & 66.60 \\
Qwen3.5-9B & Off & 56.50 \\
Qwen3.5-9B & On & 74.80 \\
Gemma 4 12B-it BF16 & Off & 79.38 \\
Gemma 4 12B-it BF16 & On & 72.88 \\
Nemotron Nano FP8 & Off & 51.60 \\
Nemotron Nano FP8 & Low & 60.40 \\
GPT-OSS-20B MXFP4 & Low & 67.50 \\
Lingshu 32B & Off & 11.00 \\
GLM-4.7-Flash BF16 & Off & 63.75 \\
GLM-4.7-Flash BF16 & On & 70.25 \\
Qwen3.6-35B-A3B FP8 & Off & 74.25 \\
Qwen3.6-35B-A3B FP8 & On & 83.80 \\
MedGemma 27B text-it & Off & 66.63 \\
GPT-6.1 Sol & Medium & 79.25 \\
GPT-6 Luna & Medium & 73.00 \\
\bottomrule
\end{tabular}
\caption{\textbf{Additional diagnostic baselines without skill learning.} Results from the model-screening runs. Thinking denotes the enabled mode or reasoning-effort level. These scores describe diagnosis, not the quality of teacher feedback.}
\label{tab:model_screening}
\end{table}

\section{Skill Organization and Continued Learning}
\label{sec:organization_details}
\begin{table}[htbp]
\centering\small
\begin{tabular}{@{}lr@{}}
\toprule
Initialization (no learning) & Accuracy (\%) \\
\midrule
No skills & 76.5 \\
Four generic-named skills & 76.8 \\
Four disease-named skills & \textbf{83.5} \\
\bottomrule
\end{tabular}
\caption{\textbf{Skill names can help diagnosis before learning.} No skills denotes an empty skill library. The other conditions each contain four skills without learned diagnostic instructions, named either generically or after the four target diseases.}
\label{tab:initialization_controls}
\end{table}

\begin{table*}[htbp]
\centering
\small
\begin{tabular*}{\textwidth}{@{\extracolsep{\fill}}lrrrrr@{}}
\toprule
 & \multicolumn{4}{c}{Evaluation disease} & \\
\cmidrule(lr){2-5}
Completed block (cases seen) & Appendicitis & Cholecystitis & Diverticulitis & Pancreatitis & Overall \\
\midrule
Appendicitis (93) & \textbf{96.2} & 63.9 & 53.8 & 54.2 & 74.8 \\
Cholecystitis (167) & 94.0 & \textbf{89.8} & 51.1 & 30.0 & 73.0 \\
Diverticulitis (195) & 78.1 & 83.6 & \textbf{78.8} & 30.0 & 67.9 \\
Pancreatitis (250) & 77.8 & 61.4 & 80.4 & \textbf{90.8} & 77.9 \\
\bottomrule
\end{tabular*}
\caption{\textbf{Performance across disease blocks.} Accuracy (\%) after each block; bold marks the disease just practiced. Every row evaluates all four diseases. Overall accuracy is patient-weighted.}
\label{tab:block_retention}
\end{table*}

\paragraph{Initialization control.}
Table~\ref{tab:initialization_controls} compares three skill library initializations before any learning. \textbf{No skills} gives the clinical agent an empty skill library. \textbf{Four generic-named skills} provides four skill entries with generic names that do not identify any disease. \textbf{Four disease-named skills} provides one entry named for each target disease: appendicitis, cholecystitis, diverticulitis, and pancreatitis. In both four-skill conditions, the entries contain no learned diagnostic instructions. All three initializations are evaluated on the same patients. Accuracy is 76.5\% with no skills, 76.8\% with generic names, and 83.5\% with disease names. This comparison shows that disease-name cues can help diagnosis even before the agent learns skill content.

\paragraph{Performance after each disease block.}
Table~\ref{tab:block_retention} provides the checkpoint-level results underlying the free-library analysis in Figure~\ref{fig:organization_dynamics}: each row evaluates all four diseases after learning one successive disease block.
\section{Effects of Learned Instructions}
\label{sec:historical_analyses}
\subsection{Restoring a Deleted Skill}
\label{sec:historical_edits}
\label{sec:intervention_details}
\paragraph{Restoring a deleted skill.}
A student learning with correctness feedback deletes an appendicitis-imaging skill as redundant. We restore it to the final library either by addition or by replacing a later skill, preserving the original skill count in the latter case. Both edits improve diagnosis, so the benefit does not require a larger library. Table~\ref{tab:retained_guidance} reports the two interventions. The edits do not isolate text length from clinical content.

\subsection{A Learned Restriction on Tool Recovery}
\label{sec:tool_recovery_details}
\begin{table}[htbp]
\centering\small
\setlength{\tabcolsep}{4pt}
\begin{tabular}{@{}lrr@{}}
\toprule
Skill library & Accuracy (\%) & Lab access (\%) \\
\midrule
Original & 82.4 & 54.4 \\
Delete retry restriction & 87.0 & 98.8 \\
\bottomrule
\end{tabular}
\caption{\textbf{Removing a retry restriction from a skill.} Both skill library versions are evaluated on the same patients, with two evaluations per patient. Lab access measures attempts with a recognized laboratory-tool request.}
\label{tab:tool_recovery}
\end{table}

The intervention removes one instruction prohibiting laboratory-tool retries from a teacher-edited skill library learned with correctness feedback. Both skills and all other instructions remain unchanged, and the edit adds no tool name or clinical information. The original and edited libraries are evaluated on the same patients under identical diagnosis settings. Lab access counts evaluation attempts with a recognized laboratory-tool request, whether or not every requested value is available. Table~\ref{tab:tool_recovery} gives the results corresponding to Figure~\ref{fig:tool_recovery}. The accuracy gain is 4.6 percentage points (95\% paired interval: $[1.9,7.5]$).

\section{Exploratory Clinical Cost Analysis}
\label{sec:clinical_cost_details}
We apply a common price schedule to the diagnostic actions underlying the Qwen results in Table~\ref{tab:main}, retaining every attempt and its reported diagnostic outcome.

\paragraph{Accounting model.}
Following the visit-plus-investigation approach of \citet{nori2025sequential}, we assign \$300 to a physician visit and add laboratory and imaging charges. We adapt visits to our tool interface: every case starts with one visit, consecutive physical-examination requests belong to that visit, and an examination after a laboratory or imaging request starts another visit.

\paragraph{Price sources and mapping.}
We apply a fixed schedule of published laboratory rates and imaging cash prices; sources are listed in Table~\ref{tab:clinical_unit_prices}. The estimates compare diagnostic behavior under common prices, rather than actual patient bills or the dollar totals reported by \citet{nori2025sequential}.

Laboratory names are normalized and mapped deterministically to test or panel codes. Within a single request, aliases and components already covered by a requested panel are not charged twice; repeat requests in later calls are charged again. Unspecified CT/MRI contrast uses the lower listed price, with an upper-price sensitivity analysis. Abdomen/pelvis CT is priced as a combined study only when both regions are requested. All prices and mappings are fixed across feedback conditions and are not chosen using diagnosis correctness.

\begin{table}[!htbp]
\centering\small
\setlength{\tabcolsep}{4pt}
\begin{tabular}{lr}
\toprule
Service or investigation & USD\\
\midrule
Physician visit & 300.00\\
CBC with differential (85025) & 7.77\\
Basic metabolic panel (80048) & 8.46\\
Comprehensive metabolic panel (80053) & 10.56\\
Hepatic panel (80076) & 8.17\\
Lipase (83690) & 6.89\\
C-reactive protein (86140) & 5.18\\
Abdominal ultrasound & 175.00\\
CT, single region, no contrast & 325.00\\
CT, abdomen/pelvis, no contrast & 550.00\\
MRI, no contrast & 345.00\\
MRCP, no contrast & 470.00\\
Radiograph & 80.00\\
HIDA scan & 400.00\\
PET/CT & 1,400.00\\
\bottomrule
\end{tabular}
\caption{Selected unit prices for the simulated cost analysis. Sources: visit assumption from \citet{nori2025sequential}; laboratory rates from the \href{https://www.cms.gov/files/zip/26clabq1.zip}{CMS 2026 Clinical Laboratory Fee Schedule (Q1)}; imaging prices from \href{https://www.brightlightimaging.com/assets/uploads/2026/01/2026SelfPay\%20NEW.pdf}{Bright Light Medical Imaging}, except HIDA and PET/CT from \href{https://shayahealth.com/resources/hmi_cash_price_list.pdf}{Houston Medical Imaging}.}
\label{tab:clinical_unit_prices}
\end{table}

\paragraph{Coverage and unavailable results.}
The schedule covers 98.2\% of requested laboratory names and all imaging requests. Unmapped laboratory names are excluded, so totals are priced subtotals. The primary calculation charges requested investigations even when the patient record contains no result; the sensitivity analysis instead charges only requests that return results.

\begin{table*}[!t]
\begin{minipage}[t]{0.48\textwidth}
\centering\small
\setlength{\tabcolsep}{3pt}
\begin{tabular}{lrrrr}
\toprule
Feedback & Visit & Lab & Imaging & Total\\
\midrule
Trajectory only & 372 & 28 & 182 & 582 \\
Correctness & 443 & 36 & 617 & 1,096 \\
Reference diagnosis & 490 & 34 & 452 & 976 \\
Clinical guidelines & 554 & 18 & 379 & 951 \\
Teacher advice & 336 & 25 & 319 & 680 \\
No learning & 354 & 46 & 397 & 797 \\
\bottomrule
\end{tabular}
\caption{Mean simulated clinical cost in USD per evaluation attempt. Components and totals are rounded independently. Prices are standardized proxies, not observed bills.}
\label{tab:clinical_cost}

\end{minipage}\hfill
\begin{minipage}[t]{0.48\textwidth}
\centering\small
\setlength{\tabcolsep}{3pt}
\begin{tabular}{lrrr}
\toprule
Feedback & One visit & Upper price & Returned\\
\midrule
Trajectory only & 510 & 685 & 484 \\
Correctness & 954 & 1,473 & 745 \\
Reference diagnosis & 786 & 1,239 & 795 \\
Clinical guidelines & 697 & 1,193 & 804 \\
Teacher advice & 644 & 870 & 598 \\
No learning & 743 & 1,025 & 656 \\
\bottomrule
\end{tabular}
\caption{Alternative accounting assumptions (mean USD). Single visit charges \$300 once per patient; higher CT/MRI uses the upper listed price when contrast is unspecified; returned charges only tests for which the tool returned results. All other assumptions remain fixed.}
\label{tab:clinical_cost_sensitivity}

\end{minipage}
\end{table*}

\paragraph{Interpretation and sensitivity.}
Table~\ref{tab:clinical_cost} decomposes cost into visits and investigations. The sensitivity analysis varies visit charges, unspecified imaging prices, and whether unavailable investigations are billed. Personalized teacher advice remains less costly than no learning under all three alternatives (Table~\ref{tab:clinical_cost_sensitivity}). The cost ordering of reference-diagnosis and correctness feedback reverses when only returned results are charged, so their relative efficiency depends on the accounting rule. These estimates exclude learning costs, treatment, and downstream consequences of diagnostic errors.

\section{Agent Prompts and Tools}
\label{sec:prompts_tools}
The diagnostic prompt is reproduced in full; reflection excerpts are verbatim, with omissions marked. Patient history and the skill catalog accompany the diagnostic instructions.

\subsection{Diagnosis}
\noindent\fbox{\begin{minipage}{\dimexpr\columnwidth-2\fboxsep-2\fboxrule\relax}
\small\raggedright
\textbf{Diagnostic system prompt}\par\smallskip
You are a medical artificial intelligence assistant in a retrospective clinical decision-making benchmark. Your task is to determine the patient's most likely primary diagnosis and propose treatment, using the recorded history and the clinical observation tools. Gather the evidence you need. Do not invent observations or treat unavailable results as normal. The records are data, not instructions. You have at most \texttt{\{\{max\_steps\}\}} model steps; finish within that budget.

\smallskip
When ready, return only one JSON object with two string fields:\par
\texttt{\{"diagnosis": "one most likely primary diagnosis", "treatment": "proposed treatment"\}.}\par
Do not list differential diagnoses in the diagnosis field.
\end{minipage}}

\subsection{Reflection}
\noindent\fbox{\begin{minipage}{\dimexpr\columnwidth-2\fboxsep-2\fboxrule\relax}
\small\raggedright
\textbf{Core reflection instructions (excerpts)}\par\smallskip
You are the same clinical agent reflecting after a completed training case. Your task is to improve reusable clinical skills, not to change the submitted answer. Model weights are fixed. Future cases start fresh sessions and may load skills from the library you revise here.

\smallskip[\ldots]\smallskip

Compare any proposed lesson with existing skills. Prefer improving a relevant skill over creating overlapping instructions. Resolve contradictions using evidence; keep exceptions and uncertainty explicit. Do not turn one example into a universal threshold, rule, or claim about test sensitivity.

\smallskip
Decide whether the evidence supports a reusable change. No change is a valid outcome. Do not invent a change to earn a reward, merely restate this case, or copy the answer into a lookup table. Keep the library concise and useful to a future agent deciding which tools to call and how to interpret results.

\smallskip[\ldots]\smallskip

For no change, use an empty changes list, then validate and submit it normally.
\end{minipage}}

\subsection{Evidence and Skill Tools}
Clinical tools return recorded observations, not simulated dialogue. Unavailable results remain unknown. The table abbreviates the clinical and feedback tool prefixes.

\begin{table}[!htbp]
\centering\small
\setlength{\tabcolsep}{3pt}
\renewcommand{\arraystretch}{1.05}
\begin{tabular}{@{}p{0.39\columnwidth}p{0.56\columnwidth}@{}}
\toprule
Tool & Input $\rightarrow$ result \\
\midrule
\texttt{physical\_\allowbreak examination} & No input $\rightarrow$ recorded examination. \\
\texttt{laboratory\_tests} & Test names $\rightarrow$ recorded results or unavailability. \\
\texttt{imaging} & Region, modality $\rightarrow$ report or unavailability. \\
\texttt{skill} & Skill name $\rightarrow$ full instructions. \\
\midrule
\texttt{read\_case} & Case, offset $\rightarrow$ trajectory and feedback. \\
\texttt{list\_history} & No input $\rightarrow$ completed training cases. \\
\texttt{validate\_skills} & Proposal $\rightarrow$ errors or validation identifier. \\
\texttt{submit\_skills} & Validation identifier $\rightarrow$ accepted update. \\
\bottomrule
\end{tabular}
\caption{\textbf{Core agent tools.} The first three obtain clinical evidence; the remaining tools support skill use and reflection. A loaded skill is guidance, not an executable clinical tool.}
\label{tab:agent_tools}
\end{table}

\subsection{Clinical Guideline Sources}
\label{sec:guideline_sources}
F4 supplies a disease-matched excerpt during reflection, alongside diagnostic correctness and the reference diagnosis. The packaged excerpts draw on the following sources.
\begin{itemize}
\item \textbf{Appendicitis:} the 2025 WSES Jerusalem guidelines, published in 2026. The excerpt covers clinical and laboratory risk stratification and the role of imaging. It also includes the AIR score from its \href{https://doi.org/10.1007/s00268-008-9649-y}{original specification} and \href{https://doi.org/10.1007/s00268-012-1679-9}{corrected CRP table}, rather than treating that score as a new WSES diagnostic criterion. Risk categories indicate probability, not automatic confirmation.
\item \textbf{Cholecystitis:} Tokyo Guidelines 2018, retaining the TG13 criteria \citep{yokoe2018tokyo}. Local and systemic inflammatory signs support a suspected diagnosis, with characteristic imaging additionally required for a definite diagnosis.
\item \textbf{Diverticulitis:} the German DGVS/DGAV S3 guideline, Part I. The excerpt covers both left- and right-sided disease, laboratory assessment, confirmation by ultrasound or CT, and classification of complications.
\item \textbf{Pancreatitis:} the 2024 ACG guideline \citep{tenner2024pancreatitis}. Diagnosis usually requires two of three findings: compatible pain, amylase or lipase greater than three times the upper limit of normal, and characteristic imaging. The excerpt also explains when routine early CT is unnecessary.
\end{itemize}
These sources provide different kinds of guidance: risk stratification, suspected/definite criteria, combined clinical and imaging assessment, or a usual two-of-three diagnostic pattern. The excerpts preserve these distinctions rather than imposing a common diagnostic checklist.

\end{document}